\documentclass[10pt,twocolumn,letterpaper]{article}

\usepackage{preprint}
\usepackage{theme}

\usepackage[T1]{fontenc}
\usepackage{algorithm}
\usepackage{algpseudocode}
\usepackage{tikz}
\usetikzlibrary{arrows.meta,positioning}
\usepackage{tabularx}
\usepackage{wrapfig}
\usepackage{placeins}
\usepackage{colortbl}

\definecolor{specblue}{HTML}{245D80}
\definecolor{specgreen}{HTML}{287568}
\definecolor{specamber}{HTML}{AA682B}
\definecolor{rankfirst}{HTML}{5CB860}
\definecolor{ranksecond}{HTML}{A3D6A5}
\definecolor{rankthird}{HTML}{DAF0DB}

\usepackage[pagebackref,breaklinks,colorlinks,allcolors=aggielightmaroon]{hyperref}

\title{Spec-WAM: Efficient World-Action Models with\\
Feedback-Grounded Speculative Inference}

\author{Siyuan Yang$^{1,*}$, Ping He$^{2,*}$, Soheil Kolouri$^{2}$, Zhengzhong Tu$^{1}$}
\affiliation{$^{1}$Texas A\&M University, $^{2}$Vanderbilt University}
\contribution{$^{*}$Equal contribution}

\begin{document}

\begin{abstract}

World-action models (WAMs) generate robot actions from video-generation priors, but their iterative denoising delays every response to a new observation. Computing ahead during action execution can reduce this delay, yet the predicted video and actions may become inconsistent with the observations that actually arrive. We introduce Spec-WAM, a training-free speculative inference framework in which the pretrained WAM verifies video and action states drafted before they are needed. Across control decisions, the same pretrained WAM drafts the next video-action trajectory while the robot executes its current action chunk; when the real observation arrives, drafts that pass verification are reused, and rejected ones fall back to a recovery pass that runs in parallel. Within each decision, Spec-WAM extrapolates the model's clean-action estimates to draft upcoming denoising states and verifies them in a single batched query, so several denoising steps advance per sequential call. On RoboTwin~2.0 with unseen instructions, Spec-WAM preserves the task success of native inference across three WAMs; with Next Forcing, it reaches 93.2\% success at a mean feedback-to-action latency of 147\,ms, about half that of Faster-WAM, which retrains its model to generate less future video. On a real-world Franka-FR3 arm, Spec-WAM reduces OpenWAM's mean latency by $1.78\times$.

\end{abstract}
\maketitle

\section{Introduction}
\label{sec:intro}

World-action models (WAMs) transfer video-generation priors to robot control
by learning visual dynamics together with action generation
\citep{li2026lingbotva,xu2026nextforcing,openwam2026}.
At each decision, the model generates an \emph{action chunk} (a short sequence of robot actions) and uses observations collected during execution
as feedback for the next decision.
This process requires many sequential network evaluations to denoise
video and action states, and because this computation follows every new
observation, it delays the robot's response to changes in the scene.
We therefore target \textbf{feedback-to-action latency}, the interval
from submitting feedback to receiving the next action chunk, and evaluate
its trade-off with task success.

Recent work reduces WAM inference cost by building less future prediction
into training, as in Fast-WAM and Faster-WAM
\citep{yuan2026fastwam,zhao2026fasterwam}, by caching and runtime
optimization \citep{liu2024teacache,ma2025realtime}, or by overlapping
inference with action execution \citep{black2025realtime}.
In each case, a chunk conditioned on a new observation still waits for the
full inference after it.
For a pretrained WAM that retains future prediction, we ask: \emph{can
computation prepared during action execution shorten the response to the
next observation?}
Such computation starts from predicted feedback, so it reduces latency only
if checking it and completing the accepted part take less time than
generating the decision anew.

\begin{figure*}[t]
\centering
\includegraphics[width=\linewidth]{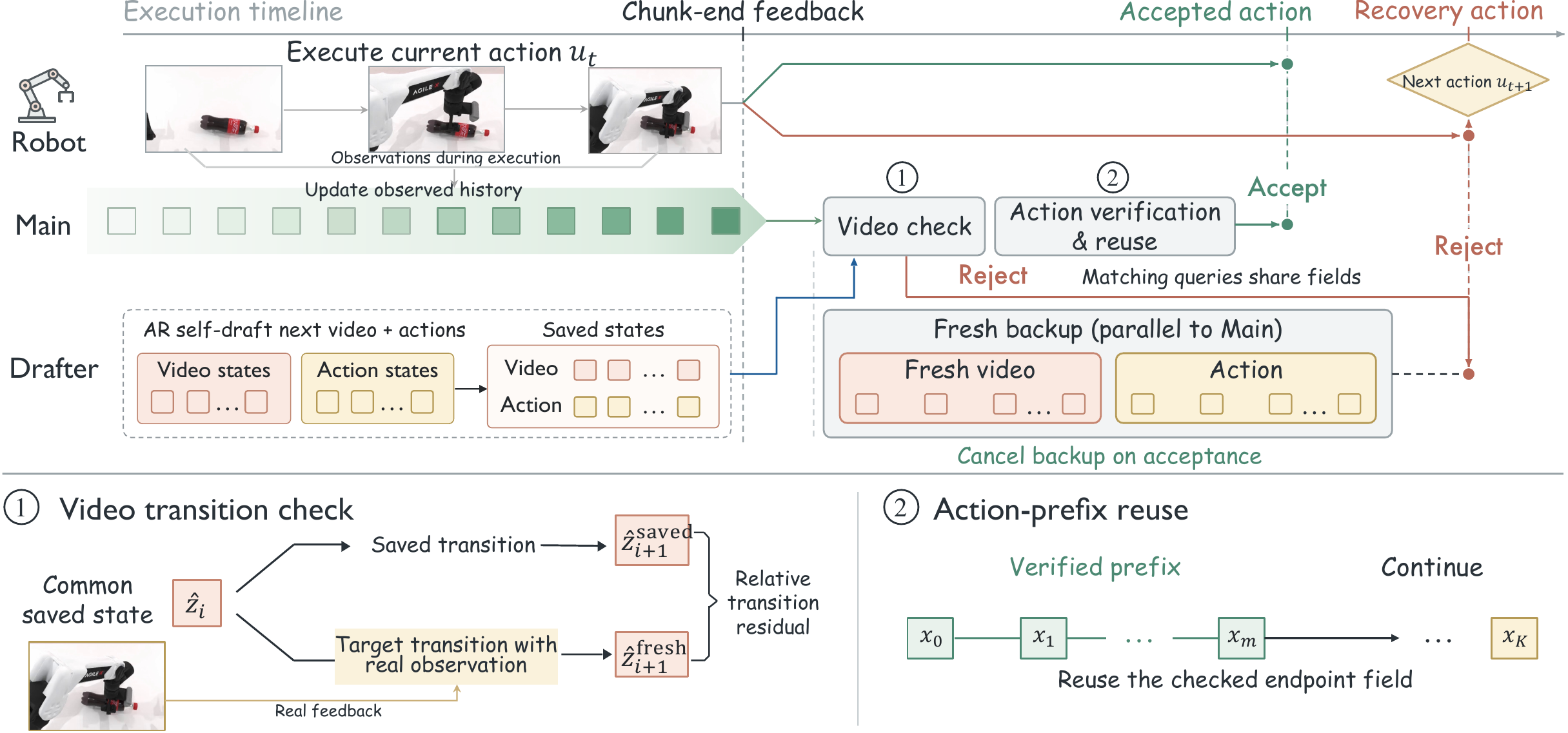}
\vspace{-8pt}
\caption{\textbf{Spec-WAM pipeline.}
Main and Drafter are replicas of one pretrained WAM on two GPUs.
While the robot executes $u_t$, Drafter prepares an autoregressive draft
of the next video and actions. When feedback arrives, Main checks the
draft's video (1) and, in checked continuation, its action prefix (2),
while Drafter starts recovery under the real observation. An accepted
draft supplies $u_{t+1}$ and cancels recovery; direct action reuse skips
(2). On one GPU, recovery runs only after a rejected check
(Section~\ref{sec:deployment-results}). The lower panels detail (1) and (2)
(Section~\ref{sec:verification}).}
\label{fig:specwam-pipeline}
\vspace{-8pt}
\end{figure*}

We introduce \textbf{Spec-WAM}, a training-free framework that applies one
principle, \emph{compute ahead; commit after feedback}, along the two
sequential axes of WAM inference, which determine where such computation is
prepared and checked (Figure~\ref{fig:specwam-pipeline}).
Along the \textbf{execution axis}, the next decision depends on feedback
produced while the current chunk executes; during this window, the same
pretrained WAM autoregressively drafts the next video--action trajectory
from predicted feedback.
When the real observation arrives, the model checks the saved trajectory
under it: video that passes is reused, and the next action is obtained by
checked continuation from saved action states that pass their own check,
or by direct action reuse of the action drafted with the accepted video,
which skips the action check.
Rejected or unfinished candidates fall back to recovery, which generates
the next chunk under the real observation; a second GPU hosting another
model replica runs recovery alongside verification, so a rejected draft
costs little more than recovery alone.
Along the \textbf{denoising axis}, each model evaluation takes the
preceding denoising state as input.
As in speculative decoding and parallel sampling
\citep{leviathan2023speculative,shih2023parallel}, Spec-WAM drafts later
action-denoising states by extrapolating model outputs already computed
and checks them in one batched evaluation, so an accepted prefix advances
several denoising steps per sequential call.
The execution axis thus moves computation before feedback, and the
denoising axis reduces the cost of checking and completing it afterward.

Reusing prepared video and actions must respect how each model couples the
two streams.
LingBot-VA and Next Forcing generate actions after, and conditioned
on, the predicted video \citep{li2026lingbotva,xu2026nextforcing}, whereas
OpenWAM-$\alpha$ denoises both streams jointly \citep{openwam2026}.
Spec-WAM applies the same \textbf{draft--verify--reuse} procedure to both,
forming every check as a complete query of the pretrained model, so
it preserves each model's video--action dependencies but not its exact
sampling trajectory.

Most existing accelerations make each denoising trajectory
cheaper, by caching outputs across steps \citep{openwam2026,ye2026dreamzero}
or by reducing execution overhead with compilation and CUDA Graphs.
Spec-WAM changes when the trajectory is computed and how much of it remains
after feedback, so it combines with these optimizations and further lowers
the latency of OpenWAM with all three enabled
(Section~\ref{sec:deployment-results}).

On RoboTwin~2.0 with unseen instructions and a second GPU for
recovery, Spec-WAM keeps task success within 1\,pp of native inference on
all three WAMs, and its three configurations are the fastest in our
comparison (Table~\ref{tab:quality}). With Next Forcing, it responds in
146.68\,ms at 93.23\% success, against 290.82\,ms at 92.52\% for
Faster-WAM; on OpenWAM-$\alpha$, it lowers latency from 286.13 to
224.00\,ms at 94.01\% versus 93.73\% success. Batched verification reduces
Next Forcing's sequential action-model calls from 51 to 4.02. On one GPU,
where recovery follows verification, execution-axis drafting still lowers
Next Forcing's latency from 328.08 to 157.85\,ms ($2.08\times$) against the
same four-step video schedule and batched action solver, with 92.58\% versus
91.92\% success. On a Franka FR3 arm, Spec-WAM
lowers OpenWAM's mean latency from 452.24 to 254.65\,ms ($1.78\times$)
with comparable success
(Sections~\ref{sec:deployment-results} and~\ref{sec:robot}).
Our contributions are:

\begin{itemize}[leftmargin=*]
 \item \textbf{Dual-Axis Speculation.}
 We combine batched evaluation of analytic denoising candidates with
 autoregressive self-drafting during action execution.

 \item \textbf{Feedback-Grounded Verification and Reuse.} We check prepared trajectories under the real observations and obtain the action by checked continuation or direct action reuse.

 \item \textbf{Cross-Architecture Acceleration Framework.}
 We develop a training-free framework that supports both video-conditioned inverse-dynamics models and joint video--action diffusion models,
 and show on OpenWAM that it further lowers latency on top of caching,
 compilation, and CUDA Graphs.

\end{itemize}

\begin{figure}[t]
\centering
\includegraphics[width=\linewidth]{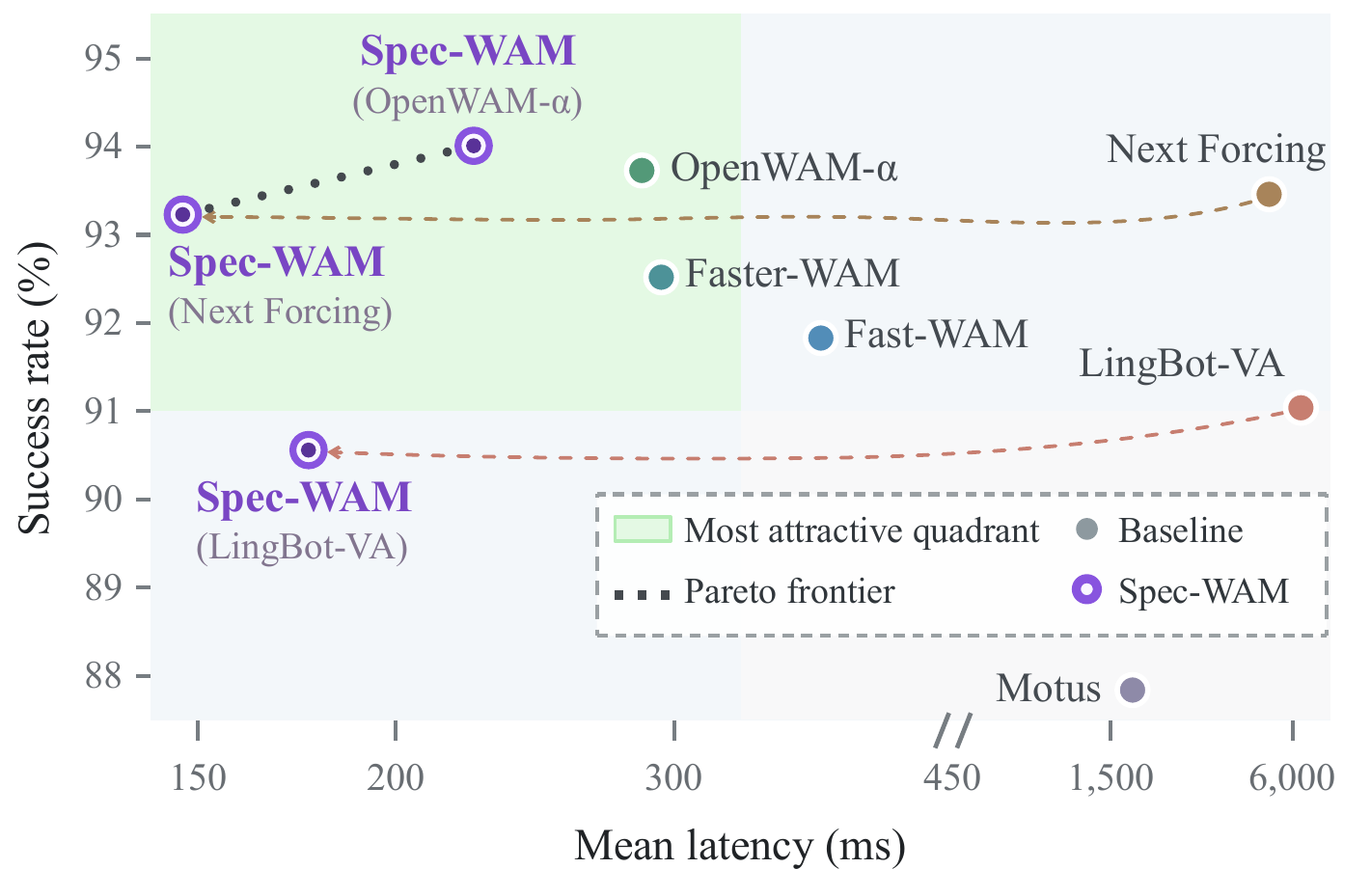}
\caption{\textbf{Success--latency trade-off on RoboTwin 2.0.}
Points show average success and mean latency from Table~\ref{tab:quality}.
Dots trace the Pareto frontier; dashed arrows link baselines to their
Spec-WAM variants. Green marks the lower-latency, higher-success region.
The log latency axis is compressed above 450\,ms.}
\label{fig:quality-latency}
\end{figure}

\section{Related Work}
\label{sec:related}

\paragraph{World-action models.}
WAMs connect visual dynamics modeling with robot action generation.
Cosmos Policy incorporates actions into a video diffusion
process, while DreamZero jointly generates future video and actions
\citep{kim2026cosmospolicy,ye2026dreamzero}.
LingBot-VA develops causal video--action prediction, and Next Forcing extends its prediction objective to multiple
future chunks \citep{li2026lingbotva,xu2026nextforcing}.
OpenWAM systematically examines architecture, video--action information
flow, and denoising schedules \citep{openwam2026}.
Recent efficiency-oriented designs modify how future representations
are used at inference. Fast-WAM retains video co-training but omits future-video
generation at inference, whereas Faster-WAM computes future
representations once and selectively reuses them during action denoising
\citep{yuan2026fastwam,zhao2026fasterwam}.
Spec-WAM accelerates pretrained WAMs without additional training while retaining future-video prediction. It prepares video--action trajectories during robot execution and verifies them under new observations, reusing accepted video predictions and action-denoising states.

\paragraph{Speculative inference and parallel denoising.}
Speculative decoding verifies proposed tokens through batched target
evaluations \citep{leviathan2023speculative,chen2024sequoia}.
For diffusion models, ParaDiGMS and ParaTAA parallelize sampling through
iterative refinement of candidate trajectories
\citep{shih2023parallel,tang2024parataa}, while stochastic speculative
diffusion uses transition-based acceptance and correction to preserve
target distributions
\citep{debortoli2025speculativediffusion,soen2026blockverification}.
In action generation, Spec-VLA relaxes token acceptance using
action-space distances \citep{wang2025specvla}, and FLASH trains a
lightweight action drafter and checks its proposals at selected
denoising times to select an executable action prefix
\citep{niu2026flash}.
Spec-WAM instead accepts a prefix of the denoising trajectory for an entire action chunk and resumes denoising from the last accepted state. Its candidate states are constructed from previously computed model outputs and verified in a batch, without a separately trained drafter.

\paragraph{Asynchronous control and efficient execution.}
Asynchronous inference overlaps action generation with robot
execution.
Real-time chunking uses inpainting to keep the new chunk consistent with
the actions that will execute while it is being generated
\citep{black2025realtime}.
Predictive WAMs also exploit the execution window to prepare
subsequent decisions \citep{rhoda2026dva,zhang2026lingbotva2}, and
WAMachine reuses middle-layer residuals across denoising steps and rebinds
observations within this window \citep{liu2026wamachine}.
DexWorldModel performs early denoising under predicted visual
features while the robot executes its current action
\citep{deng2026dexworldmodel}.
When the next observation arrives, it updates the conditioning
and resumes denoising from a preset intermediate flow time.
Spec-WAM instead checks the prepared trajectory under the new
observation, reuses it only if the check passes, and otherwise falls back
to recovery; the always-accept ablation in
Section~\ref{sec:verification-experiments} measures what this check
contributes.

\section{Preliminaries}
\label{sec:prelim}
\begin{figure*}[t]
\centering
\includegraphics[width=\linewidth]{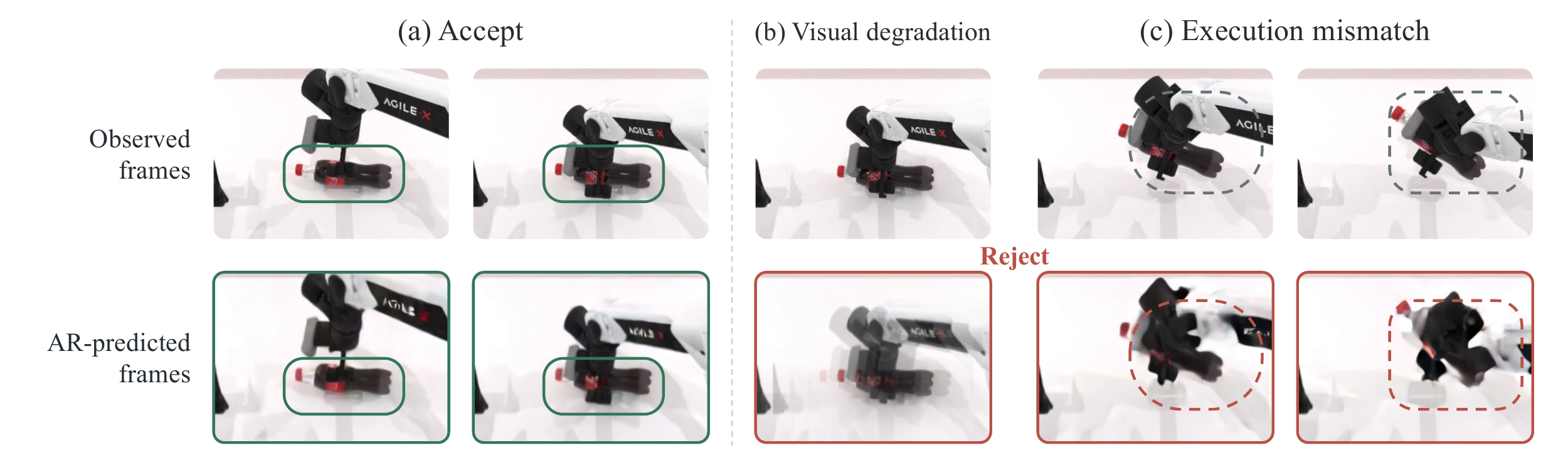}
\vspace{-5mm}
\caption{\textbf{Autoregressive drafts can diverge from execution.}
Next Forcing examples show (a) an accepted draft that agrees with later
observations and (c) a rejected draft compared with observations after
recovery.}
\label{fig:self-draft-comparison}

\end{figure*}

\paragraph{WAM inference.}
Let $t$ index control decisions and $i$ index denoising states within one
decision. At decision $t$, a pretrained WAM with parameters $\theta$
generates an action chunk $u_t$ from the observed history $H_t$, the camera
observations and executed actions available at that decision; task
conditioning is left implicit. At denoising index $i$, $z_i$ is the video
latent and $x_i$ the normalized state of the entire action chunk, whose
final value gives $u_t$. The two streams have noise levels $\sigma_i^v$ and
$\sigma_i^a$, which need not coincide.

\paragraph{Feedback-to-action latency.}
Executing $u_t$ yields new observations, the feedback that establishes
$H_{t+1}$. We define feedback-to-action latency, or simply \emph{latency},
as the time from submitting this feedback to receiving $u_{t+1}$. It
includes the work that remains after submission: encoding the new
observations and committed actions into the model's history, and generating
$u_{t+1}$. It excludes sensor capture, actuation, and the execution window
of $u_t$, so computation completed while $u_t$ executes does not count
toward latency.

\paragraph{Batched verification.}
Checking candidate denoising states requires one network evaluation per
state, but these evaluations are mutually independent and can be issued as
one batched query. Let a query of $k$ states perform $C_k$ operations
and transfer $Q_k$ bytes. For compute throughput $\Pi$ and memory bandwidth
$\beta$, the roofline model bounds its execution time $T_k$
\citep{williams2008roofline}:
\begin{equation}
  T_k \ge \max\left\{
    \frac{C_k}{\Pi},\, \frac{Q_k}{\beta}
  \right\}.
  \label{eq:roofline}
\end{equation}
A batch reads the weights and shared conditioning once and pays
kernel-dispatch overhead once \citep{wang2020timebasedroofline}, so while
$Q_k/\beta$ dominates, added states cost little time; once $C_k/\Pi$
dominates, each adds proportional cost. Table~\ref{tab:batch-cost}
reports the measured $T_k/T_1$, the cost of checking $k$ states relative to one.

\section{Spec-WAM}
\label{sec:method}
\label{sec:verify}

Spec-WAM computes candidate denoising states before the model evaluations
that would produce them, and keeps a candidate only after the
pretrained model checks it (Figure~\ref{fig:specwam-pipeline}). Candidates
come from analytic drafts within a decision (Section~\ref{sec:action}) and
autoregressive drafts made while the current chunk executes
(Section~\ref{sec:execution}). Section~\ref{sec:verification}
defines the checks, including the two ways to obtain the action after the
video passes, and Section~\ref{sec:overlap} shows what each model's
video--action coupling lets these checks share and reuse.

\subsection{Denoising-axis speculation}
\label{sec:action}

Within a decision, each solver step needs the model's velocity
at the previous state, so $S$ steps make $S$ dependent queries. We draft
several next states without model evaluation and check them in one batched
query on the model's own grid, so one sequential round can advance several steps.

\paragraph{Analytic drafts.}
Under fixed conditioning, let $v^\ast(x,\sigma)$ be the model's action
velocity on the grid $\sigma_0>\cdots>\sigma_S=0$, with
$h_i=\sigma_{i+1}-\sigma_i$ and Euler steps
$x_{i+1}=x_i+h_i v^\ast(x_i,\sigma_i)$. On the linear
flow-matching path $x_\sigma=(1-\sigma)x_{\mathrm{clean}}+\sigma\xi$,
whose velocity is $\xi-x_{\mathrm{clean}}$, an evaluated state $x_i$
estimates the clean chunk as $\bar x_i=x_i-\sigma_i v^\ast_i$. As in
self-speculative diffusion
\citep{debortoli2025speculativediffusion,soen2026blockverification}, the
draft reuses these outputs: it extrapolates the estimates of the last two
evaluated states, $x_{j-1}$ and $x_j$,
\begin{equation}
 \widehat{\bar x}(\sigma)=
 \begin{cases}
 \bar x_j+\dfrac{\sigma-\sigma_j}{\sigma_j-\sigma_{j-1}}(\bar x_j-\bar x_{j-1}),
       &\sigma\ge\sigma_{\mathrm{hold}},\\[4pt]
 \bar x_j, &\sigma<\sigma_{\mathrm{hold}},
 \end{cases}
 \label{eq:drafter}
\end{equation}
and converts the result back to the velocity
$\widehat v(x,\sigma)=(x-\widehat{\bar x}(\sigma))/\max(\sigma,\epsilon_{\mathrm{num}})$.
At $j=0$, $\bar x_0$ is held. From $y_0=x_j$, the draft takes
$k=\min(K,S-1-j)$ steps $y_{r+1}=y_r+h_{j+r}\widehat v(y_r,\sigma_{j+r})$
without model evaluation. \mbox{We set $\sigma_{\mathrm{hold}}=0.33$},
$\epsilon_{\mathrm{num}}=10^{-4}$, and $K=S-1$.

\paragraph{Why drafts can be accepted.}
At a drafted state $y_r$ with $\sigma=\sigma_{j+r}$ and
$h=h_{j+r}$, let $\bar x^\ast_r=y_r-\sigma v^\ast(y_r,\sigma)$ be the
model's clean estimate and $\widehat{\bar x}_r=\widehat{\bar x}(\sigma)$
the drafted one. Both velocities divide an offset from a clean estimate by
$\sigma$, so the draft deviates from the model's step by
\begin{equation}
 y_{r+1}-\bigl(y_r+h\,v^\ast(y_r,\sigma)\bigr)
 =\frac{h}{\sigma}\bigl(\bar x^\ast_r-\widehat{\bar x}_r\bigr).
 \label{eq:draft-defect}
\end{equation}

\setlength{\columnsep}{8pt}
\begin{wraptable}{r}{0.555\linewidth}
\vspace{-12pt}
\centering\footnotesize
\setlength{\tabcolsep}{1.5pt}
\caption{Batch cost. $k$: states per batched query; $T_k/T_1$: its time
relative to a one-state query; Queries: sequential queries per decision,
native $\to$ Spec-WAM.}
\label{tab:batch-cost}
\begin{tabular*}{\linewidth}{@{\extracolsep{\fill}}lccc@{}}
\toprule
 & $k$ & $T_k/T_1$ & Queries\\
\midrule
Next Forcing & $\le$49 & 1.52--2.00 & 51$\to$4.02\\
OpenWAM-$\alpha$ & 10 & 1.25 & 4$\to$1\\
\bottomrule
\end{tabular*}
\vspace{-10pt}
\end{wraptable}
\noindent Relative to the model's step $(h/\sigma)(y_r-\bar x^\ast_r)$, this
is the error of the drafted clean estimate divided by
$\lVert y_r-\bar x^\ast_r\rVert$. Long drafts therefore pass where the
clean estimate changes little or nearly linearly, which extrapolation
follows at high noise. The denominator shrinks with $\sigma$, so below
$\sigma_{\mathrm{hold}}$ the draft holds $\bar x_j$ instead of
extrapolating.

\paragraph{Batched checking.}
All drafted states are known in advance, so one batched query,
with the known velocity at $y_0$, gives the model's step from each of them
for the check in Section~\ref{sec:verification}. A round that accepts $m$
transitions replaces about $mT_1$ of sequential queries with $T_k$ and
lowers latency only if $T_k<mT_1$: $m$ depends on how predictable the clean
estimate is, and $T_k/T_1$ on how slowly query time grows in $k$
(Section~\ref{sec:prelim}). Table~\ref{tab:batch-cost} shows a wide margin
for the action-only solver and a smaller one for the joint query.

\setlength{\columnsep}{0.3125in}

\subsection{Autoregressive self-drafting}
\label{sec:execution}
\label{sec:temporal}

Decision $t{+}1$ is conditioned on the feedback produced while
$u_t$ executes, so native inference starts only after that feedback
arrives. Spec-WAM instead uses the execution window, which does not count
toward latency (Section~\ref{sec:prelim}): the same pretrained WAM extends
a predicted history by one chunk, the \emph{autoregressive draft},
\begin{equation}
 \begin{aligned}
 \mathcal T_{t+1}&=\operatorname{Draft}_\theta(\widetilde H_{t+1}),\\
 H_{t+1}&=\operatorname{Ground}(H_t,u_t,\mathcal O_{t+1}).
 \end{aligned}
 \label{eq:ground}
\end{equation}
In $\widetilde H_{t+1}$, the model's predicted video stands in for
the observations of executing $u_t$; $H_{t+1}$ adds the actual observation
$\mathcal O_{t+1}$ when feedback arrives. Asynchronous execution also
computes during the execution window, but it conditions the next chunk on
the observations available when that computation starts
\citep{black2025realtime}. The draft is instead conditioned on predicted
feedback and used only after the actual feedback checks it. It saves its
video and action denoising states, the model outputs needed for checking
or continuation, and the action it assumes. Checks query a context built
from $H_{t+1}$ without the draft's private history or caches, so a check
does not condition on the prediction it evaluates
(Figure~\ref{fig:self-draft-comparison}).

A draft is usable only if it is finished when feedback arrives
and assumes the published action; otherwise recovery runs under
$H_{t+1}$ (Section~\ref{sec:overlap}). Because an accepted draft was
computed on predicted history, a background pass after acceptance,
\emph{reanchoring}, rebuilds the next draft's history from the real
observation and the published action within the new execution window.
During execution, models with a key/value history also encode the
observed frames as they arrive into a private copy of the history, which
feedback commits if the observations and the published action match.

\begin{table}[t]
\centering
\small
\setlength{\tabcolsep}{4pt}
\renewcommand{\arraystretch}{1.0}
\newcommand{\deltasr}[1]{{\fontsize{6}{7}\selectfont\color{black!65}#1}}
\newcommand{\shadebeforedelta}[2]{%
  \multicolumn{1}{>{\columncolor{#1}[\tabcolsep][0pt]}r@{\hspace{1.5pt}}}{#2}}
\newcommand{\lastcolcolor}[2]{%
  \multicolumn{1}{@{}>{\columncolor{#1}[1pt][0pt]}r@{}}{#2}}

\caption{
\textbf{Success--latency comparison on RoboTwin~2.0.}
Success rate (\%) in clean and randomized settings and mean latency (ms);
$^{\dagger}$ marks published success rates, and we run the other rows with
unseen instructions. Small numbers give the change in average success (pp)
of Spec-WAM over native inference of the same model. Green marks the top
three per column.
}
\label{tab:quality}

\begin{tabular}{@{}lrrr@{\hspace{1.5pt}}l@{\hspace{3pt}}r@{}}
\toprule
Method & Clean & Rand. & \multicolumn{2}{c@{\hspace{3pt}}}{Avg.} & Lat.\ (ms)
\\
\midrule

Fast-WAM$^{\dagger}$
    & 91.88 & 91.78 & 91.83 & & 371.26 \\

Faster-WAM$^{\dagger}$
    & 92.78 & 92.26 & 92.52 & & 290.82 \\

Motus$^{\dagger}$
    & 88.66 & 87.02 & 87.84 & & 1,769.24 \\

\midrule

LingBot-VA
    & 91.54 & 90.51 & 91.04 & & 6,383.76 \\

\quad\textbf{+ Spec-WAM}
    & 90.84 & 90.25 & 90.56 & \deltasr{$-0.48$} & \lastcolcolor{ranksecond}{176.14} \\

Next Forcing
    & \cellcolor{rankfirst}94.36 & \cellcolor{rankthird}92.50 & \shadebeforedelta{rankthird}{93.46} & & 5,009.50 \\

\quad\textbf{+ Spec-WAM}
    & \cellcolor{ranksecond}94.32 & 92.04 & 93.23 & \deltasr{$-0.23$} & \lastcolcolor{rankfirst}{146.68} \\

OpenWAM-$\alpha$
    & 93.96 & \cellcolor{ranksecond}93.48 & \shadebeforedelta{ranksecond}{93.73} & & 286.13 \\

\quad\textbf{+ Spec-WAM}
    & \cellcolor{rankthird}94.17 & \cellcolor{rankfirst}93.85 & \shadebeforedelta{rankfirst}{94.01} & \deltasr{$+0.28$} & \lastcolcolor{rankthird}{224.00} \\

\bottomrule
\end{tabular}

\end{table}

\subsection{Feedback-grounded verification}
\label{sec:verification}

A drafted transition can differ from the model's own update
because an analytic draft approximates the model's velocity or because an
autoregressive draft was computed under predicted history. One residual
measures both. Let $\Phi_i(y;c)$ be one explicit
Euler update of the model's solver from state $y$ under condition $c$,
where $c_{\mathrm{pred}}$ is the condition used to build the draft and
$c_{\mathrm{real}}$ the one given by the observed history; for a joint
model, $y$ contains both streams. A drafted transition from
$\widehat y_i$ to $\widehat y_{i+1}$ has residual
$r_i=\widehat y_{i+1}-\Phi_i(\widehat y_i;c_{\mathrm{real}})$, which
splits into
\begin{equation}
 r_i=\underbrace{\widehat y_{i+1}-\Phi_i(\widehat y_i;c_{\mathrm{pred}})}_{
 \text{candidate numerical defect}}
 +\underbrace{\Phi_i(\widehat y_i;c_{\mathrm{pred}})
 -\Phi_i(\widehat y_i;c_{\mathrm{real}})}_{
 \text{change in conditioning}}.
 \label{eq:residual-decomposition}
\end{equation}
For an analytic draft, $c_{\mathrm{pred}}=c_{\mathrm{real}}$ and
only the defect of Equation~\ref{eq:draft-defect} remains; for an
autoregressive draft, the second term can fail the check even when the
draft follows its predicted condition closely. Verification computes $r_i$
from the saved states and one query under $c_{\mathrm{real}}$; the
decomposition only explains its sources.

\paragraph{Video-trajectory verification.}
With video velocity $F_v$, $h_i^v=\sigma_{i+1}^v-\sigma_i^v$, and
saved update $d_i=\widehat z_{i+1}-\widehat z_i$
(Figure~\ref{fig:specwam-pipeline}(1)), the video part of $r_i$ is
$r_i^v=d_i-h_i^vF_v(\widehat z_i;c_{\mathrm{real}})$. The residual-ratio gate scores one transition $i^\star$, the
saved state in the verification query whose noise level is closest to a
probe level $\sigma_{\mathrm{probe}}$, and accepts the drafted video if
\begin{equation}
 g_v=\frac{\operatorname{RMS}(r_{i^\star}^v)}
 {\operatorname{RMS}(d_{i^\star})}\le\tau_v,
 \label{eq:video-ratio}
\end{equation}
with RMS over all latent coordinates, that is, if the model's
correction is at most a fraction $\tau_v$ of the saved update. This one
transition decides for the whole video, and
Figure~\ref{fig:video-gate-ablation} measures the effect of the gate on
success.

\paragraph{Action-prefix verification and continuation.}
With action velocity $F_a$, a condition $c$ containing the
observed history and the selected video, and
$h_i^a=\sigma_{i+1}^a-\sigma_i^a$, the action part of $r_i$ is
\begin{equation}
 e_i=\widehat x_{i+1}-\bigl(\widehat x_i+h_i^aF_a(\widehat x_i;c)\bigr),
 \label{eq:defect}
\end{equation}
and the model's step has length
$\ell_i=\operatorname{RMS}(h_i^aF_a(\widehat x_i;c))$. From the window's
start $j$, with accumulated defect $D$ and path length $L$, we accept the longest prefix $m$ for which every $q\le m$
satisfies
\begin{equation}
 D+\sum_{r=0}^{q-1}\operatorname{RMS}(e_{j+r})
 \le\tau_a\left(L+\sum_{r=0}^{q-1}\ell_{j+r}\right),
 \label{eq:budget}
\end{equation}
with RMS over active normalized action coordinates. For an
analytic draft, the budget thus bounds the step-weighted average of the
relative error in Equation~\ref{eq:draft-defect}. The solver resumes from
the last accepted state (Figure~\ref{fig:specwam-pipeline}(2)) with the
velocity already evaluated there; if none is accepted, it takes one Euler
step and queries the new state, so every round advances at least one grid
step and all states stay on the model's grid. Unlike speculative sampling
for diffusion models
\citep{debortoli2025speculativediffusion,soen2026blockverification}, the
test preserves neither the model's distribution nor the dense solution,
so task success is evaluated empirically (Section~\ref{sec:experiments}).
In checked continuation, the same test applies to an accepted
autoregressive draft's saved action states under $c$, carrying $D,L$ from
the accepted prefix; direct action reuse instead returns the drafted action
without this test (Section~\ref{sec:overlap}).
For RoboTwin~2.0 (Table~\ref{tab:quality}), we use
$\sigma_{\mathrm{probe}}=0.95$ and $\tau_a=0.1$.

\subsection{Dependency-aware execution}
\label{sec:overlap}
\begin{table}[t]
\caption{\textbf{Success--latency comparison on LIBERO-Plus.}
Success rate (\%) under seven distribution shifts and mean latency (ms).
$^{\dagger}$Success rates from the original publications; latencies are
measured in our setup. Green marks the top three per column.}
\label{tab:libero-plus}
\centering\fontsize{8}{9.5}\selectfont
\setlength{\tabcolsep}{1pt}
\begin{tabular*}{\linewidth}{@{\extracolsep{\fill}}lrrrrrrrrr@{}}
\toprule
& \multicolumn{8}{c}{Success rate (\%) $\uparrow$}
& \multicolumn{1}{c}{Lat.\,$\downarrow$} \\
\cmidrule(lr){2-9}
\cmidrule(l){10-10}
Method & Cam. & Robot & Lang. & Light & Bkg. & Noise & Lay. & Avg. & (ms) \\
\midrule
Fast-WAM$^{\dagger}$
& 18.8 & 45.7 & 70.1 & 83.2 & 45.7 & 29.8 & 62.7 & 49.1 & 378.23 \\
Faster-WAM$^{\dagger}$
& \cellcolor{ranksecond}53.8 & \cellcolor{rankthird}71.6 & \cellcolor{rankfirst}94.7 & 96.3 & 61.3 & \cellcolor{ranksecond}63.6 & \cellcolor{ranksecond}79.1 & \cellcolor{ranksecond}73.6 & \cellcolor{rankthird}298.33 \\
Cosmos-Policy$^{\dagger}$
& \cellcolor{rankfirst}75.8 & 63.3 & 81.7 & \cellcolor{rankthird}96.5 & \cellcolor{ranksecond}88.9 & \cellcolor{rankfirst}92.7 & \cellcolor{rankfirst}82.2 & \cellcolor{rankfirst}82.2 & 432.36 \\
\midrule
OpenWAM-$\alpha$
& 36.0 & \cellcolor{ranksecond}77.5 & \cellcolor{ranksecond}88.2 & \cellcolor{rankfirst}98.0 & \cellcolor{rankthird}87.9 & 41.3 & \cellcolor{rankthird}78.5 & 70.4 & \cellcolor{ranksecond}284.70 \\
\quad\textbf{+ Spec-WAM}
& \cellcolor{rankthird}37.1 & \cellcolor{rankfirst}78.1 & \cellcolor{ranksecond}88.2 & \cellcolor{ranksecond}97.5 & \cellcolor{rankfirst}89.0 & \cellcolor{rankthird}42.6 & 77.8 & \cellcolor{rankthird}70.8 & \cellcolor{rankfirst}220.40 \\
\bottomrule
\end{tabular*}
\vspace{-4pt}
\end{table}
After feedback, an accepted draft supplies the next action, and an
unusable or rejected one is replaced by recovery. What either branch can
take from the draft depends on how the model couples video and actions.
A saved state can always be evaluated again under new
conditioning, but a saved model output is reused only if its whole query
is unchanged: conditioning, video and action states, noise levels,
guidance, and cache context. A per-model adapter enforces this rule.

\paragraph{Video-conditioned action generation.}
In LingBot-VA and Next Forcing, actions are generated after the video and
conditioned on it \citep{li2026lingbotva,xu2026nextforcing}, so a change
of video invalidates earlier action outputs but not the saved action
states. Checking the drafted actions after acceptance would add a
sequential pass to every accepted decision, so these models use direct
action reuse, which keeps the video-to-action dependency but does not test
the action against the new observation
(Section~\ref{sec:axes} compares both choices). After
rejection, recovery regenerates the video, re-evaluates a few saved action
states under it, keeps the saved prefix that passes, and solves only the
remaining steps; on Next Forcing, it keeps all 49 drafted transitions in
65.0\% of rejections (Section~\ref{sec:main-results}).

\paragraph{Joint video--action denoising.}
In OpenWAM-$\alpha$, each query takes both streams and their
noise levels and returns both velocities,
$(v^v,v^a)=F_\theta(z,x,\sigma^v,\sigma^a;H_{t+1})$ \citep{openwam2026}.
The video probe and the action check query paired states of the same
saved trajectory, so checked continuation evaluates both in one batched
query, and continuation pairs each new action state with the saved video
state at the same index. With caching and compilation enabled,
Section~\ref{sec:deployment-results} instead uses direct action reuse with
a single paired probe. Recovery runs the released joint schedule, which
regenerates video and actions together.

\section{Experiments}
\label{sec:experiments}

We evaluate the latency and task success of Spec-WAM on three WAMs
(Section~\ref{sec:main-results}), then ablate feedback-grounded video
verification and separate the sources of the latency reduction
(Section~\ref{sec:verification-experiments}). We then examine single-GPU
deployment and optimized inference backends
(Section~\ref{sec:deployment-results}) and deployment on a physical robot
(Section~\ref{sec:robot}).

\subsection{Experimental setup}
\label{sec:setup}

\begin{figure}[t]
\centering
{\captionsetup{position=top,skip=4pt}
\captionof{table}{\textbf{Sources of the latency reduction.}
Each row adds one change to native inference with 25 video steps.
SR (\%), $\Delta$SR (pp) against native inference, and mean latency (ms).}
\label{tab:axes}
}
\centering\small
\setlength{\tabcolsep}{2.5pt}
\begin{tabular*}{\linewidth}{@{\extracolsep{\fill}}lrrr@{}}
\toprule
 & SR & $\Delta$SR & mLat.\\
\midrule
\multicolumn{4}{@{}l}{\textit{LingBot-VA}}\\
Native & 91.04 & -- & 6,383.76\\
+ 4 video steps, batched solver & 89.83 & $-1.21$ & 333.18\\
Spec-WAM & 90.56 & $-0.48$ & 176.14\\
\midrule
\multicolumn{4}{@{}l}{\textit{Next Forcing}}\\
Native & 93.46 & -- & 5,009.50\\
+ 4 video steps, batched solver & 91.92 & $-1.54$ & 333.10\\
Spec-WAM & 93.23 & $-0.23$ & 146.68\\
\bottomrule
\end{tabular*}
\par\vspace{6pt}
\includegraphics[width=\linewidth]{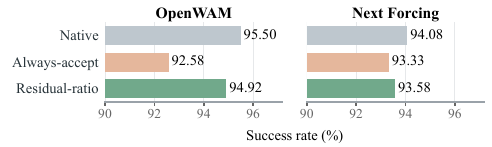}
{\captionsetup{skip=3pt}
\captionof{figure}{\textbf{Video-verification ablation.}
Both speculative variants retain action checks; the residual-ratio gate
uses $\tau_v=0.2$.
Runs use seen instructions.}
\label{fig:video-gate-ablation}
}
\vspace{-8pt}
\end{figure}

On RoboTwin~2.0 \citep{chen2025robotwin2}, which has 50 tasks in clean and
randomized settings, we evaluate 100 episodes per task drawn from the
official evaluation seeds, with unseen instructions unless stated otherwise. Configurations are compared on the
same task--setting--seed units. On LIBERO-Plus \citep{fei2025liberoplus},
which perturbs camera viewpoints, robot initial states, language
instructions, lighting, backgrounds, sensor noise, and object layouts, we
evaluate OpenWAM-$\alpha$ with and without Spec-WAM.
Baselines are Fast-WAM \citep{yuan2026fastwam}, Faster-WAM
\citep{zhao2026fasterwam}, Motus \citep{bi2025motusunifiedlatentaction},
Cosmos-Policy on LIBERO-Plus \citep{kim2026cosmospolicy}, and the native
inference of LingBot-VA, Next Forcing, and OpenWAM-$\alpha$
\citep{li2026lingbotva,xu2026nextforcing,openwam2026}, each on one GPU;
the main comparison uses two GPUs for Spec-WAM, while the
deployment study also evaluates one (Section~\ref{sec:deployment-results}).
On LingBot-VA and Next
Forcing, drafts and recovery use four video steps and an accepted video
returns its drafted action; on OpenWAM-$\alpha$, drafts and recovery keep
the released ten-step joint denoising schedule with velocity cache, and
drafted actions are checked. Latency is the mean feedback-to-action
latency (Section~\ref{sec:prelim}). The main comparison uses H100 GPUs
without compilation.

\subsection{Main quality--latency results}
\label{sec:main-results}
Across the three models of Table~\ref{tab:quality}, Spec-WAM stays within
1\,pp of the success of native inference, because a draft is used only
after it passes the check under the observations that arrive
(Section~\ref{sec:verification-experiments}). Under the seven distribution
shifts of LIBERO-Plus, OpenWAM-$\alpha$ with Spec-WAM averages 70.8\%
success against 70.4\% for native inference, stays within 1.3\,pp of it
under every shift, and lowers mean latency from 284.70 to 220.40\,ms, the
lowest in Table~\ref{tab:libero-plus}.
The latency reduction depends
on how much sequential computation the native program performs after
feedback. LingBot-VA and Next Forcing denoise video in 25 steps before
inferring actions and take seconds per decision; four video steps with the
batched action solver account for most of the reduction, and
autoregressive drafts, prepared while the previous chunk executes, roughly
halve the rest (Section~\ref{sec:axes}); together, they lower latency from
6,383.76 to 176.14\,ms on LingBot-VA and from 5,009.50 to 146.68\,ms on
Next Forcing. Both models accept about two
thirds of their drafts, yet Next Forcing gains more from them because
recovery keeps the drafted actions that still pass the check under the
regenerated video: after a rejection, it keeps all 49 drafted transitions
in 65.0\% of cases, against 26.4\% on LingBot-VA, so its rejected
decisions take 261.13\,ms instead of 320.06\,ms. The released OpenWAM-$\alpha$ program
already uses a velocity cache and responds in 286.13\,ms. Spec-WAM keeps
its ten-step joint schedule, so the reduction to 224.00\,ms comes from
drafts alone, and it is smaller because checking a draft costs a large
share of the released program's latency.

Spec-WAM obtains these reductions \textbf{without additional training},
whereas Fast-WAM and Faster-WAM train models that generate less future
video. With a second GPU, Next Forcing with Spec-WAM responds in
146.68\,ms at 93.23\% success, against 290.82\,ms at 92.52\% for
Faster-WAM. In
Figure~\ref{fig:quality-latency}, the
three Spec-WAM configurations are the fastest, and Next Forcing and
OpenWAM-$\alpha$ with Spec-WAM form the Pareto frontier.

\subsection{Ablations}
\label{sec:verification-experiments}

\paragraph{Effect of feedback-grounded video verification.}
Figure~\ref{fig:video-gate-ablation} compares native inference with two
speculative variants: always accepting the drafted video and selecting it
with the residual-ratio gate. Both retain action checks, and all runs use seen instructions.
On Next Forcing, native inference uses 25 video steps and the speculative
variants use four.
Video verification improves success over always-accept by 2.33\,pp on
OpenWAM and 0.25\,pp on Next Forcing, reaching 94.92\% and 93.58\%,
respectively. Native inference achieves 95.50\% and 94.08\%. Always
accepting also reuses drafts whose predicted video diverges from
execution, such as the rejected draft in
Figure~\ref{fig:self-draft-comparison}(c).

\paragraph{Sources of the latency reduction.}
\label{sec:axes}
Table~\ref{tab:axes} adds the parts of Spec-WAM one at a time. On
LingBot-VA, most of the reduction comes from four video steps with the
batched action solver (Table~\ref{tab:batch-cost}); autoregressive
drafts then lower mean latency by a further factor of 1.89,
with success within 0.5\,pp of native inference. Accepted decisions take
91.89\,ms with the drafted action returned directly; checking it as well
raises them to 169.87\,ms and mean latency to 232.97\,ms. Skipping the check
trades success for latency: on Next Forcing with seen instructions and one
GPU, direct actions succeed in 93.17\% of 1,200 episodes, against 95.00\%
with checked continuation; on OpenWAM-$\alpha$, where the check shares the
joint query that scores the video, the gap is 0.42\,pp. Rejected decisions take 320.06\,ms,
close to the 333.18\,ms without drafts.
Next Forcing shows the same pattern, with a further factor of 2.27 from
autoregressive drafts; its accepted decisions take 92.32\,ms, and its
rejected ones take 261.13\,ms, below the 333.10\,ms without drafts. With its video
program fixed, the batched action solver alone cuts Next Forcing's
sequential action-model calls from 51 to 4.02, with four calls in 9,025 of
9,481 chunks, and succeeds in 95.2\% of 1,124 episodes, against 94.7\% for
the native solver. On OpenWAM-$\alpha$, shortening
the released ten-step program to two or four steps instead lowers success
to 89.67\% and 90.17\%.

\subsection{Single-GPU and optimized backends}
\label{sec:deployment-results}
While the main comparison uses two GPUs and uncompiled models,
Spec-WAM's latency reduction remains on one GPU and adds to an optimized
inference backend.

\begin{table}[t]
\centering\small
\caption{\textbf{Spec-WAM under other deployment settings.}
Mean latency (ms) on H100. The Next Forcing reference uses four video
steps and the batched action solver; Next Forcing rows are timed
separately from Tables~\ref{tab:quality} and~\ref{tab:axes}, and
OpenWAM-$\alpha$ runs on one GPU.}
\label{tab:single-gpu-deployment}
\label{tab:optimized-backend}
\begin{tabular*}{\linewidth}{@{\extracolsep{\fill}}lrrr@{}}
\toprule
Setting & Reference & Spec-WAM & Speedup\\
\midrule
\multicolumn{4}{@{}l}{\textit{Next Forcing: number of GPUs}}\\
One GPU & 328.08 & 157.85 & $2.08\times$\\
Two GPUs & 324.29 & 135.61 & $2.39\times$\\
\midrule
\multicolumn{4}{@{}l}{\textit{OpenWAM-$\alpha$: inference backend}}\\
Compile + cache & 118.13 & 83.41 & $1.42\times$\\
\quad + CUDA Graphs & 97.23 & 66.52 & $1.46\times$\\
\bottomrule
\end{tabular*}
\end{table}

\paragraph{Speedup without a second GPU.}
On one GPU, Spec-WAM lowers Next Forcing's mean latency from 328.08 to
157.85\,ms ($2.08\times$) against a reference with the same four-step video
schedule and batched action solver, so the gain comes from
execution-axis drafting alone; on two GPUs the speedup is
$2.39\times$ (Table~\ref{tab:single-gpu-deployment}). The single replica
drafts during execution, checks the draft after feedback, and recovers only after a rejected check, so a rejected decision pays for
the check and recovery in turn. Over 1,200-episode evaluation,
success is 92.58\% against 91.92\% for the reference.

\paragraph{Speedup on top of an optimized backend.}
With velocity caching and compilation in both configurations,
Spec-WAM with direct action reuse lowers OpenWAM-$\alpha$'s mean latency
from 118.13 to 83.41\,ms ($1.42\times$); with CUDA Graphs also enabled in
both, it lowers mean latency from 97.23 to 66.52\,ms ($1.46\times$)
(Table~\ref{tab:optimized-backend}), and from 265.29 to 182.96\,ms ($1.45\times$) on an
RTX~4090~D.
With CUDA Graphs on H100, an
accepted decision takes 41.04\,ms, under half of the reference's
97.23\,ms, and a rejected one takes 117.63\,ms because recovery follows the
check on one GPU.
On the RTX~4090~D, compiled direct action reuse reaches 93.20\% success versus 94.17\% for the released reference.

\subsection{Real-world deployment}
\label{sec:robot}
\begin{figure}[t]
\centering
\includegraphics[width=\linewidth]{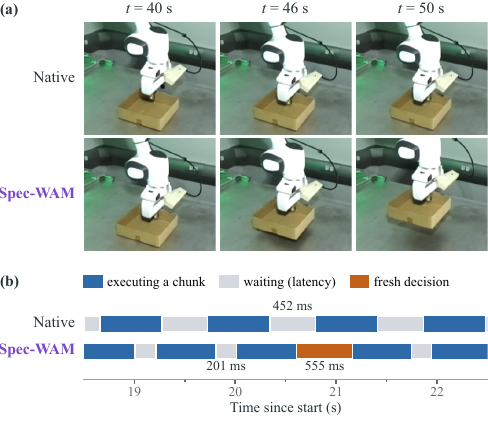}
\caption{\textbf{Box pick-up on a Franka FR3.} One paired trial with the
same box placement and sampling seed. (a)~Exterior-camera frames at the
same times after the start. (b)~A 4\,s excerpt of the same
trial. Each chunk has eight actions (0.53\,s); the labels give one wait
of each kind.}
\label{fig:robot}
\end{figure}

On a Franka FR3 arm, Spec-WAM lowers the mean latency of
OpenWAM-$\alpha$ from 452.24 to 254.65\,ms ($1.78\times$) while maintaining comparable success (Figure~\ref{fig:robot});
over six paired trials, the speedup of each pair lies between $1.75\times$ and $1.82\times$. We
fine-tune OpenWAM-$\alpha$ on 64 demonstrations to pick up a cardboard box,
with an exterior and a wrist camera as input, and run it at 15\,Hz; a
trial succeeds when the box is lifted by 8\,cm and held for 1\,s. After
each chunk of eight actions, the robot holds its pose until the next chunk
arrives, so after every 0.53\,s chunk it waits 452.24\,ms on average with
native inference and 254.65\,ms with Spec-WAM. The deployment combines the two settings of
Section~\ref{sec:deployment-results}: one RTX~4090, compilation and the
velocity cache in both configurations, and direct action reuse in
Spec-WAM, with a fresh decision after five consecutive reuses. Every draft
was ready when its feedback arrived. Of 317 Spec-WAM decisions, 265 reuse
a draft and take 195.43\,ms; the other 52 are fresh decisions, 48 after
five reuses and only 4 after a rejected check, and take 556.43\,ms
because the check precedes recovery on one GPU
(Figure~\ref{fig:robot}b).
On average, Spec-WAM shortens the pause between chunks by 198\,ms,
nearly three action intervals at 15\,Hz.

\section{Conclusion}
\label{sec:conclusion}

Spec-WAM computes ahead along the denoising and execution axes and commits
only after feedback: it checks analytic drafts in batched queries and
autoregressive drafts, prepared during execution, under the new
observation. Reuse follows each model's video--action coupling: after
video acceptance, the action is either the one drafted with the video or
continued from saved action states that pass their own check. Without
additional training, Spec-WAM keeps success within 1\,pp of native
inference on three WAMs and lowers latency most where native inference
computes the most after feedback. Under the seven distribution shifts of
LIBERO-Plus, it stays within 1.3\,pp of native inference on OpenWAM-$\alpha$.
This latency reduction remains on one GPU ($2.08\times$ on Next Forcing),
adds to velocity caching, compilation, and CUDA Graphs ($1.46\times$ on
OpenWAM-$\alpha$), and carries over to a physical robot ($1.78\times$).

{
    \small
    \bibliographystyle{ieeenat_fullname}
    \bibliography{refs}
}

\end{document}